\documentclass[letterpaper]{article}
\usepackage{aaai2027}
\usepackage[hyphens]{url}
\usepackage{graphicx}
\usepackage{natbib}
\usepackage{caption}
\usepackage{booktabs}
\usepackage{amsmath}
\usepackage{multirow}
\usepackage[table]{xcolor}
\usepackage{pifont}
\usepackage{algorithm}
\usepackage{algpseudocode}

\newcommand{\cmark}{\ding{51}}
\newcommand{\blackxmark}{\ding{55}}
\newcommand{\best}[1]{\textbf{#1}}
\newcommand{\second}[1]{\underline{#1}}
\newcommand{\meanstd}[2]{#1\ensuremath{\pm}#2}

\title{StructReveal-Bench: Evaluating Evidence-Aware Claim Adjudication with Selective Visualization in Data Agents}
\author{
Guohao Zhang\textsuperscript{\rm 1}\equalcontrib,
Yongshuo Chen\textsuperscript{\rm 1}\equalcontrib,
Ji Pei\textsuperscript{\rm 1}\corresponding,
Lin Xu\textsuperscript{\rm 1}\corresponding,
Shuai Yuan\textsuperscript{\rm 2}
}
\affiliations{
\textsuperscript{\rm 1}School of Information and Communications Engineering, Xi'an Jiaotong University, Xi'an, China\\
\textsuperscript{\rm 2}Software Engineering, Peking University, Beijing, China\\
\{zhangguohao, yongshuochen, ji.pei\}@stu.xjtu.edu.cn\\
linxu@xjtu.edu.cn, yuanshuai@alumni.pku.edu.cn
}

\begin{document}

\maketitle

\begin{abstract}
In raw-table analysis, correct computation can still lead to an unsupported claim when aggregate summaries obscure decisive structure. Existing benchmarks emphasize end-to-end execution or reasoning over provided charts, but rarely test whether agents can recognize insufficient evidence and acquire the structural evidence needed to justify a claim. We introduce StructReveal-Bench, a 300-instance benchmark of statistically deceptive raw-table tasks for evaluating evidence-aware claim adjudication under evidential uncertainty across five representative workflow demands. It includes a dedicated visualization-driven subset that requires agents to actively reveal otherwise hidden structure in raw data. We also propose PlotPilot, a claim-centered workflow that couples selective visualization with verification-driven local repair of conflicted support in one loop. Across GPT-5.4, Qwen3.7-plus, and DeepSeek V3.2, PlotPilot improves overall StructReveal-Bench accuracy over the best external baseline under each backbone by 6.67, 2.00, and 19.44 percentage points, respectively, while preserving competitive performance on standard data-agent benchmarks. Matched visual-access controls and two-backbone ablations suggest benefits from selective evidence acquisition and repair beyond visual access alone in the evaluated configurations. These results support treating visualization as a claim-conditioned evidence-acquisition action rather than a post-hoc presentation step.
\end{abstract}

\section{Introduction}

Data agents are typically evaluated on data access, code execution, and statistical correctness. Yet all three can succeed while the final claim remains unsupported because aggregate summaries hide subgroup reversals, regime shifts, multimodality, nonlinearity, or confounding. We call this an evidential failure: the agent stops before acquiring the structural evidence needed to fully justify the resulting claim.

Existing data-agent benchmarks emphasize executable analysis and multi-step insight generation, whereas chart and multimodal benchmarks provide visual evidence in advance \citep{qiao2023taskweaver,chen2024sheetagent,hu2024infiagentdabench,sahu2024insightbench,kafle2018dvqa,masry2022chartqa,masry2023unichart,liu2023matcha}. They rarely assess whether current evidence suffices to accept a claim or additional structural evidence is needed.

\begin{figure}[tb]
    \centering
    \includegraphics[width=0.75\linewidth]{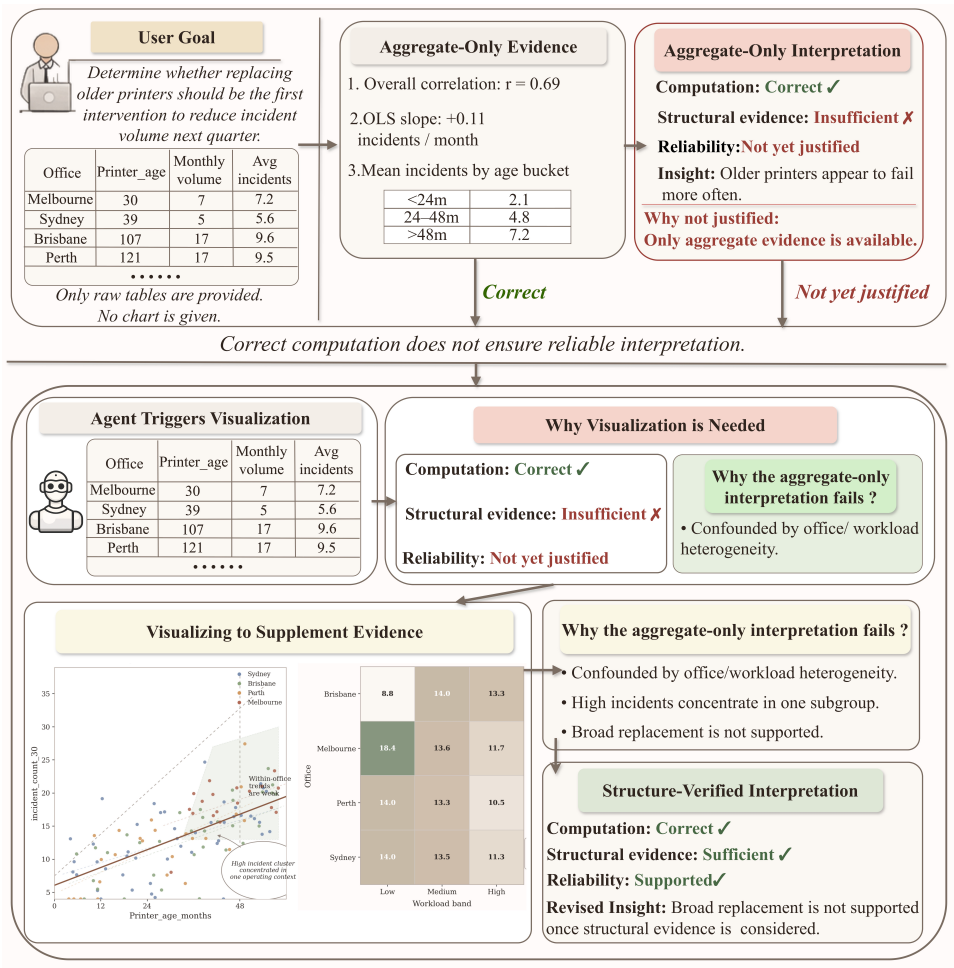}
    \caption{Motivating example: aggregate statistics support a plausible age-based claim, while a targeted view reveals hidden structure that changes the conclusion.}
    \label{fig:motivation}
\end{figure}

The central challenge is evidence-aware claim adjudication. We formulate evidential failure around three capabilities: diagnosing gaps in the current evidence, acquiring the evidence needed to resolve them, and repairing support that conflicts with newly acquired evidence. Figure~\ref{fig:motivation} illustrates this setting. StructReveal-Bench contains 300 raw-table tasks spanning five workflow-demand categories, including a dedicated visualization-driven subset. PlotPilot addresses these tasks through a claim-centered loop that diagnoses the current evidence state, acquires additional evidence when needed, and repairs only the affected support region.

Across three backbones, PlotPilot achieves the highest StructReveal-Bench accuracy while remaining competitive on InfiAgent-DABench and InsightBench. Matched visual-access controls show that plotting access and a vision backend alone do not fully explain the gains, while two-backbone ablations and trace-level analyses link the strongest improvements to selective triggering, evidence-state verification, and local repair within the claim-adjudication loop.

Our main contributions are summarized as follows:
\begin{itemize}
    \item We formulate evidential failure as a data-agent evaluation target and formalize evidence-aware claim adjudication over three states---sufficient support, insufficient support, and conflict---requiring agents to diagnose gaps, acquire missing evidence, and repair conflicted support.

    \item We introduce StructReveal-Bench, a 300-instance benchmark spanning five workflow demands, with a dedicated visualization-driven subset whose decisive structure is revealed through targeted raw-table views.

    \item We develop PlotPilot, a claim-centered workflow that combines selective visualization with verification-driven local repair and improves StructReveal-Bench accuracy across all three backbones in our experiments.
\end{itemize}

\section{Related Work}

\noindent\textbf{Data-agent evaluation.}
Existing benchmarks cover executable analysis, multi-step insight generation, spreadsheet manipulation, data narration, and code-driven or data-science code generation \citep{hu2024infiagentdabench,sahu2024insightbench,ma2024spreadsheetbench,yang2024datatales,dong2024dacode,lai2023ds1000}. They prioritize task completion and output quality over evidentially grounded data interpretations.

\noindent\textbf{Tabular reasoning under complex and imperfect evidence.}
Recent work studies table question answering, table fact verification, hybrid table-text reasoning, long-context or low-quality tables, mathematical reasoning, causal-graph queries, and table-value grounding \citep{wu2025tablebench,zhu2025tableeval,qin2025compositionalconditiontableqa,chen2020tabfact,chen2020hybridqa,li2025longtablebench,gu2025radar,tian2026tabularmath,sheth2025causalgraph2llm,yang2026datareferencing}. These benchmarks reveal limitations in structural integration, data quality, numerical reasoning, and evidence grounding. StructReveal-Bench targets plausible claims that remain unsupported because decisive structure is hidden in raw tables, evaluating whether the answer and explanation recover that structure.

\noindent\textbf{Visual evidence.}
Prior work evaluates chart reasoning \citep{kafle2018dvqa,masry2022chartqa,liu2023deplot,masry2023unichart,liu2023matcha,wang2024charxiv,masry2025chartqapro,kartha2026dashboardqa}, plot generation \citep{galimzyanov2024drawingpandas}, or misleading-chart detection \citep{lo2025misleading,chen2025misleadingchartqa,mahbub2025perils}. MatPlotAgent combines code generation, iterative debugging, and visual feedback to improve requested visualizations \citep{yang2024matplotagent}. PlotPilot instead uses claim-support diagnoses to decide when visualization is needed and how the resulting evidence should guide claim revision.

\noindent\textbf{Planning, verification, and repair.}
ReAct, Reflexion, Self-Refine, CRITIC, and ToRA improve reliability through action, feedback, refinement, tool-interactive critique, or external computation \citep{yao2023react,shinn2023reflexion,madaan2023selfrefine,gou2024critic,gou2024tora}, while tool-use agents and benchmarks emphasize task completion \citep{ma2024agentboard}. Data Interpreter uses hierarchical graph modeling and progressive verification and refinement for data-science workflows \citep{hong2025datainterpreter}. PlotPilot focuses on claim-conditioned support and counterevidence, using evidence-state verdicts rather than execution status alone to guide targeted acquisition and local repair in the same loop.

\section{Problem Definition and Benchmark Construction}

\subsection{Target Failure Mode}

Given query $q$, raw tables $D$, and candidate claim $c$, the agent must decide whether evidence suffices for acceptance or further analysis is required. We distinguish three evidence states for claim adjudication. Sufficient evidence covers the claim's required structural checks, is internally consistent, and is traceable to explicit data and observations. Insufficient evidence leaves a required check unresolved, motivating visualization for structural gaps or further analytical refinement for non-visual gaps. Conflict means newly acquired evidence contradicts the claim or a supporting dependency.

Unlike preprocessing, formula, or tool-call errors that invalidate computation \citep{lin2024knowwhattheydontknow}, evidential failure can occur despite correct operations when the evidence path is inadequate for claim acceptance. StructReveal-Bench evaluates final claim adjudication and explanation grounding in tasks that may require identifying incomplete support, acquiring additional structural evidence, and revising the claim.

\subsection{Design Principles}

StructReveal-Bench tests final claim adjudication and explanation grounding from raw tables, addressing possible support gaps, possible needs for further structural evidence, and claim retention or revision. A dedicated visualization-driven subset isolates tasks whose decisive structure is most directly revealed visually. Three principles guide the design.

\indent\textbf{Raw data only.}
Without pre-made charts, agents must decide whether further evidence is needed and whether gaps require visual or non-visual analysis before accepting a claim.

\indent\textbf{Structural diagnosis over concept recall.}
Instances test statistically deceptive patterns, with reasoning-focus annotations identifying the decisive condition for each claim.

\indent\textbf{Answer correctness plus explanation validity.}
Each instance includes a unique answer and an annotated explanation grounded in evidence for evaluating diagnosis, evidence use, answer linkage, and unsupported claims.

Accuracy alone cannot show recovery of decisive structure: correct choices may reflect superficial cues, incomplete reasoning, or favorable guesses. Thus, explanation validity complements accuracy by testing grounding in decisive structural evidence. This distinction is key to evidential failure: final answers and supporting reasoning may diverge.

\subsection{Benchmark Construction and Quality Control}

All questions, options, and explanations are newly constructed from publicly available tabular datasets and annotated by deception type, difficulty, task type, and reasoning focus. Construction enforces a unique data-supported answer and a traceable explanation for each instance; programmatic checks assess structural completeness and answer uniqueness, while independent review evaluates statistical mechanism validity, grounding, and clarity. Of 379 candidates, 288 were retained; adding 12 instances constructed under the same protocol yielded 300. Development and final evaluation instances were separate but addressed the same target deception mechanisms. Under the shared annotation protocol, independent reviewers showed substantial pre-adjudication agreement (Cohen's $\kappa=0.7433$) on instance validity, explanation adequacy, and answer uniqueness.

\begin{figure}[t]
    \centering
    \includegraphics[width=\linewidth]{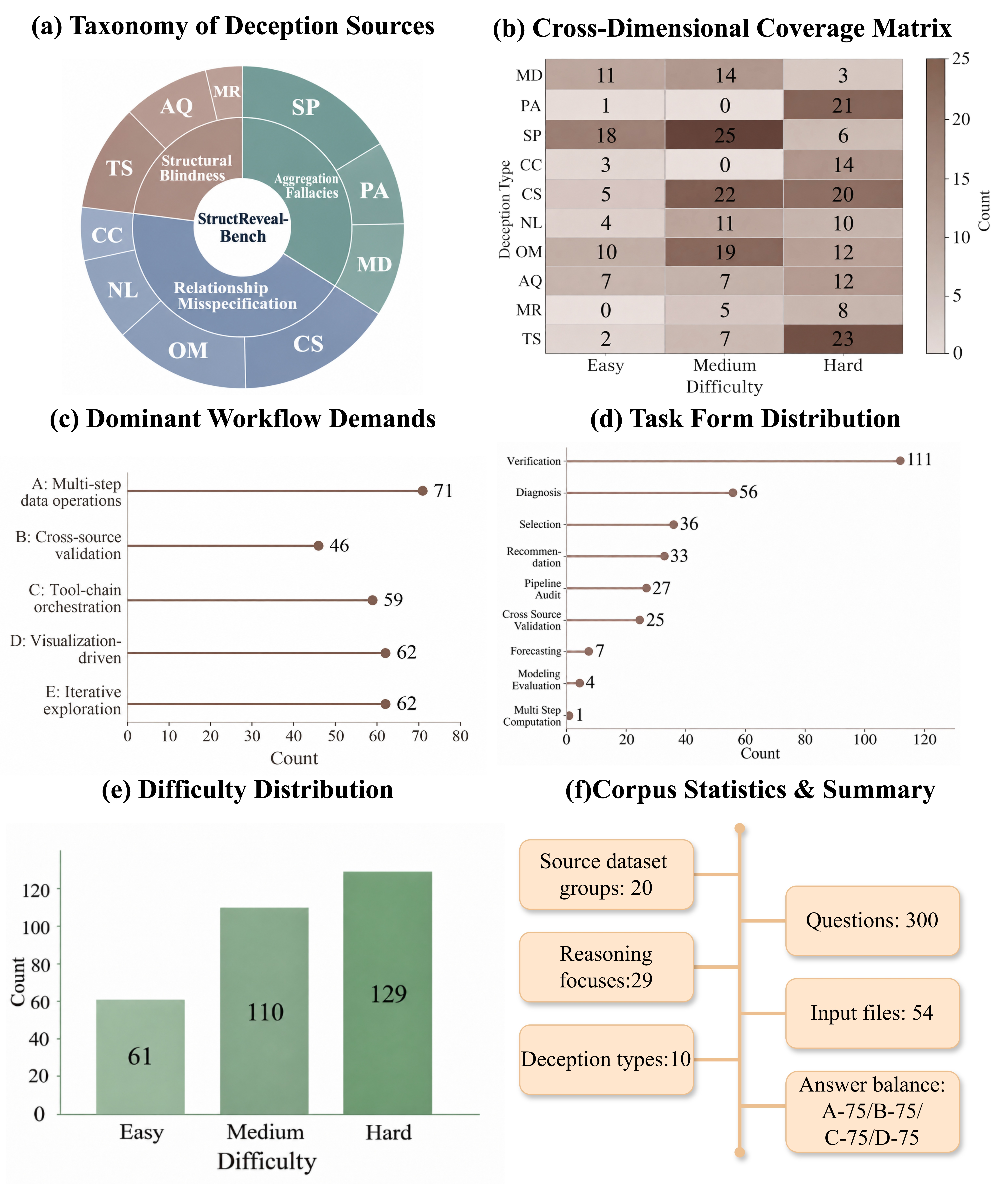}
    \caption{StructReveal-Bench composition across deception types, dominant workflow demands, task forms, difficulty, input complexity, and corpus statistics.}
    \label{fig:benchmark_compositions}
\end{figure}
\FloatBarrier

\subsection{Benchmark Composition}

StructReveal-Bench's 300 instances span deception source, dominant workflow demand, task form, difficulty, and input complexity (Figure~\ref{fig:benchmark_compositions}). Answer-choice positions are balanced within strata of these dimensions. Type D targets visualization-driven analysis; Types A, B, C, and E emphasize executable evidence construction, cross-source validation, tool orchestration, and iterative evidence acquisition. Verification and repair apply across all types. These categories identify each instance's dominant workflow demand, not mutually exclusive operations: cross-source tasks may require visualization, while visualization-driven tasks may depend on prior tabular processing and subsequent repair. This organization covers evidence gaps requiring different analytical actions within the same workflow.

The ten deception types form three families: aggregation fallacies, relationship misspecification, and structural blindness. They cover distortions caused by pooling, incorrect dependency or functional-form assumptions, and unexamined temporal, distributional, or metric structure in the underlying data. Instances span nine task forms, three difficulty levels, and both single- and multi-file tabular inputs.

Difficulty reflects evidence-path complexity. Easy instances require a direct structural check, whereas medium and hard instances increasingly require multi-step operations, cross-source validation, or comparison among competing explanations before a claim can be accepted.

\section{Closed-loop Claim Adjudication with Selective Visualization}

\begin{algorithm}[!b]
\caption{Claim-adjudication loop for selective visualization and verification-driven local repair.}
\label{alg:claim_adjudication}
\renewcommand{\textproc}[1]{\textnormal{#1}}
\begin{algorithmic}[1]
\Require query $q$, raw tables $D$, maximum iterations $T_{\max}$
\Ensure result $r$ and termination flag $z$
\State $G \gets \Call{InitializeSupportGraph}{q,D}$
\State $\pi \gets \Call{InitializePlan}{q,D,G}$
\State $c \gets \Call{ProposeInitialClaim}{q,G}$
\For{$t=1,\ldots,T_{\max}$}
    \State $E_{\mathrm{tab}} \gets \Call{ExecutePendingSteps}{\pi,D,G,c}$
    \State $G \gets \Call{RegisterEvidence}{G,E_{\mathrm{tab}}}$
    \State $S \gets \Call{ExtractSupportSubgraph}{G,c}$
    \State $(v,\mathit{diag}) \gets \Call{VerifyClaim}{c,S}$
    \If{$v=\texttt{sufficient}$}
        \State $r \gets$ \Call{SynthesizeAnswerAndExplanation}{c,S}
        \State \Return $(r,\texttt{verifier\_accepted})$
    \EndIf
    \If{$v=\texttt{insufficient}$}
        \If{\Call{NeedsStructuralEvidence}{$c,S,\mathit{diag}$}}
            \State $E_{\mathrm{vis}} \gets$
            \Statex \hspace{\algorithmicindent}\mbox{\textproc{GenerateAndAnalyzeVisualization}}(
            \Statex \hspace{\algorithmicindent}\hspace{\algorithmicindent}$\pi,D,G,c,\mathit{diag}$)
            \State $G \gets \Call{RegisterEvidence}{G,E_{\mathrm{vis}}}$
            \State $\pi \gets \Call{UpdatePlanFromEvidence}{\pi,G,\mathit{diag}}$
        \Else
            \State $\pi \gets \Call{RefinePlan}{\pi,G,\mathit{diag}}$
        \EndIf
        \State \textbf{continue}
    \EndIf
    \If{$v=\texttt{conflict}$}
        \State $\Omega \gets \Call{LocalizeConflictRegion}{S,\mathit{diag}}$
        \State $(\pi,c,G) \gets$
        \Statex \hspace{\algorithmicindent}\Call{RepairConflictedSupport}{$\pi,c,G,\Omega,\mathit{diag}$}
    \EndIf
\EndFor
\State $r \gets \Call{BudgetLimitedOutput}{c,G}$
\State \Return $(r,\texttt{max\_round})$
\end{algorithmic}
\end{algorithm}

\begin{figure*}[t]
    \centering
    \includegraphics[width=0.9\textwidth]{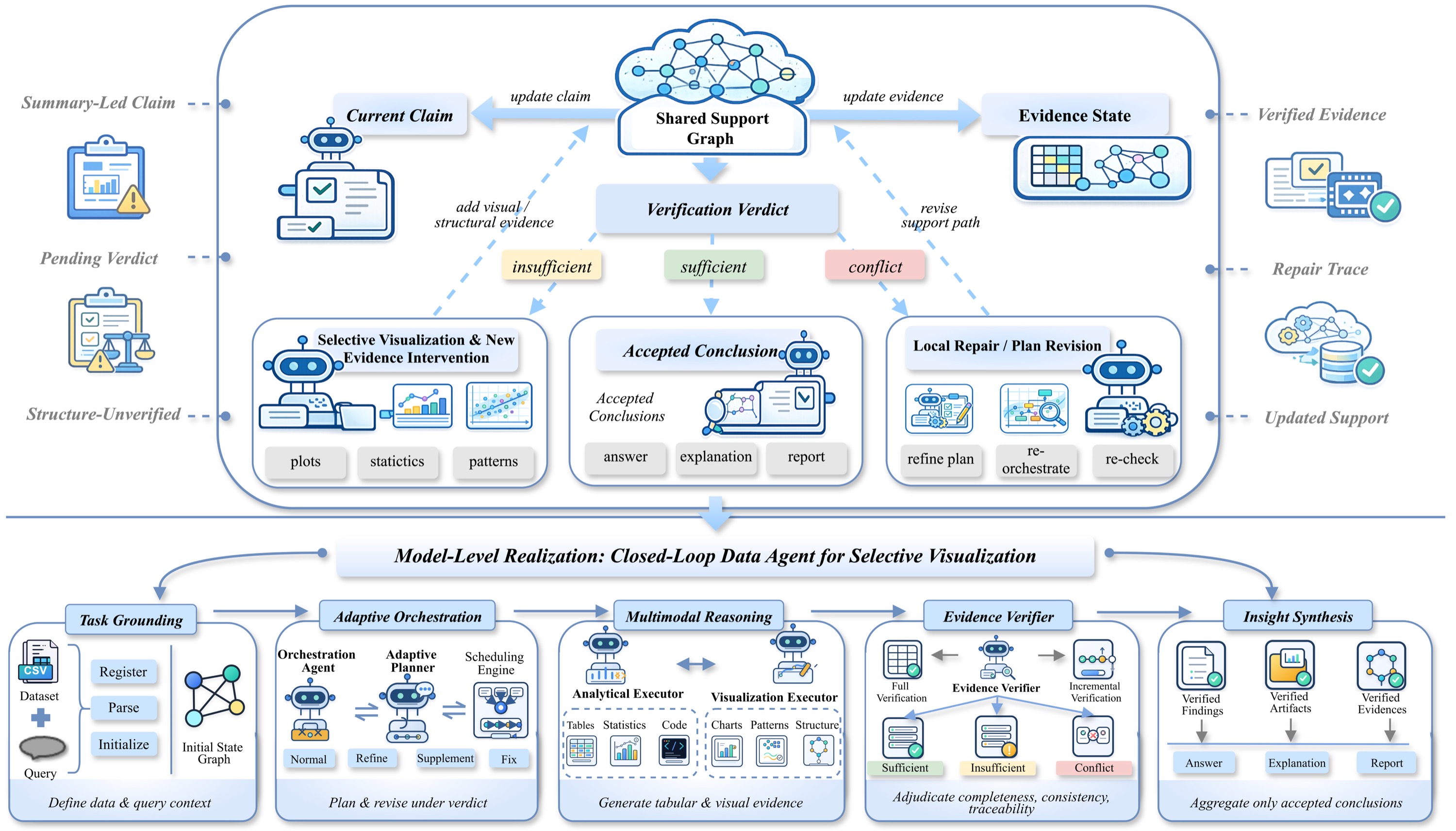}
    \caption{PlotPilot's claim-adjudication loop (top) and module-level implementation (bottom).}
    \label{fig:workflow}
\end{figure*}

\subsection{From Step Completion to Claim Support}

Successful execution does not ensure adequate claim support. Algorithm~\ref{alg:claim_adjudication} therefore distinguishes verifier-based acceptance from budget-limited termination. A sufficient verdict triggers answer synthesis; otherwise, evidence acquisition or local repair continues while budget remains. Reaching the iteration cap produces a maximum-round indication. Any accompanying result remains provisional because the final update may not have been reverified.

\subsection{Claim Adjudication over a Support Graph}

PlotPilot maintains a provenance-aware support graph $G=(V,E)$ over data, analysis steps, executable code, artifacts, charts, and insights. For a claim $c$, \textsc{ExtractSupportSubgraph} retrieves the relevant subgraph $S\subseteq G$, and \textsc{VerifyClaim} evaluates its completeness, consistency, and traceability. Completeness tests whether the claim's decisive structural conditions have been examined; consistency checks agreement across tabular, statistical, and visual evidence; and traceability links each critical judgment to explicit data and transformations. Unlike a flat execution log, the graph preserves how evidence supports or challenges the current claim, allowing verification and repair to focus on the affected dependencies within the claim's support chain.

PlotPilot begins with a provisional claim that may be retained, refined, or replaced as evidence changes. Newly acquired evidence is registered without discarding unaffected support, separating local claim revision from wholesale re-execution. Algorithm~\ref{alg:claim_adjudication} routes sufficient support to synthesis, structural insufficiency to visualization, non-visual insufficiency to plan refinement, and conflict to localized repair.

Figure~\ref{fig:workflow} maps this control logic to five modules: Task Grounding initializes the shared support graph, Adaptive Orchestration updates the plan, Multimodal Reasoning acquires evidence, Evidence Verification adjudicates the current claim against its support subgraph, and Insight Synthesis produces the final answer and its grounded explanation. 

\subsection{Selective Visualization}

Active visualization denotes generating new visual evidence from raw tables, whereas selective visualization is PlotPilot's policy of invoking it only when verification identifies an unresolved structural evidence gap. The selected view is explicitly conditioned on the diagnosed evidence gap rather than generated from a fixed plotting template. Selective visualization thus decides both whether visual evidence is needed and which view most directly adjudicates the currently unresolved claim. A suspected subgroup reversal motivates disaggregation, a possible temporal break motivates local trend inspection, and multimodality or nonlinearity motivates a distributional or relationship-focused view. PlotPilot registers the chart and its derived insight in $G$ with explicit provenance links, then re-verifies the updated claim-conditioned subgraph while budget remains. The chart is therefore an intermediate diagnostic artifact, not a conclusion in itself.

\subsection{Local Repair}

Verification acts as a control signal rather than a correctness certificate. When evidence conflicts with a claim, PlotPilot repairs only the implicated plan step, claim, or dependency within the affected support path while preserving unaffected computation. Depending on the diagnosis, repair may revise the claim, replace an unsupported dependency, or run targeted follow-up analysis, followed by re-verification if budget remains.
A generic retry instead revisits analysis without first identifying the source of inconsistency. Local repair uses provenance links to identify a bounded support region implicated by the verifier diagnosis. Preserving unaffected evidence aligns repair with the triggering conflict and avoids overwriting upstream reasoning.
This bounded update preserves provenance continuity, enabling the verifier to compare repaired support with the triggering evidence state.

\section{Experimental Setup}

\subsection{Evaluation Benchmarks}

We use InfiAgent-DABench and InsightBench for standard analytical execution and insight synthesis, and StructReveal-Bench for evidence-aware claim adjudication across five workflow demands, including a visualization-driven subset requiring structural evidence acquisition under uncertainty.

\subsection{Baselines and Variants}

GPT-5.4 and Qwen3.7-plus use native vision; DeepSeek V3.2 is paired with GPT-4o-mini. Baselines are DAAgent on InfiAgent-DABench, AgentPoirot on InsightBench, and TaskWeaver, PandasAI, and SheetAgent on StructReveal-Bench. DeepSeek matched visual-access controls add PlotPilot's plotting tools and GPT-4o-mini vision without changing baseline workflows. Variants isolate visualization access, adaptive triggering, and repair under matched conditions.

\subsection{Evaluation Protocols and Metrics}

We follow benchmark protocols: Accuracy for InfiAgent-DABench; ROUGE-1, EVS, and AES-Prec for InsightBench; and Answer Accuracy for StructReveal-Bench. ROUGE-1 is auxiliary; EVS measures explanation validity, and AES-Prec measures support for extracted structural and conclusion-linkage claims. Trace-level metrics cover visualization-trigger alignment, evidence-state Macro-F1, false-sufficient rate, conflict recall, and claim-repair transitions.

Each StructReveal-Bench configuration runs three times; unrounded means determine comparisons, rankings, and deltas, with sample standard deviations reported. Trace-level process analyses use one complete run per backbone. Methods share benchmark inputs and output schema; matched-access controls align visual access. A separate manual audit, distinct from trace-level analyses and explanation-judge validation, labels 150 intermediate verifier calls as sufficient, insufficient, or conflict. Repair transitions compare pre- and post-repair claims with benchmark answers. DeepSeek V3.2 judges explanations with fixed, method-anonymized prompts and deterministic decoding. Across 120 stratified outputs from each of InsightBench and StructReveal-Bench, human--human and judge--human agreement was substantial for EVS and claim-level AES, with small aggregate score gaps. Repeated judge runs varied negligibly under the tested settings.

\begin{table}[!b]
\centering
\small
\setlength{\tabcolsep}{2.2pt}
\begin{tabular}{ll cccc}
\toprule
\multirow{2}{*}{Agent}
& \multirow{2}{*}{Backbone}
& \multicolumn{4}{c}{Accuracy} \\
\cmidrule(lr){3-6}
& & All & Easy & Medium & Hard \\
\midrule
DAAgent
& GPT-5.4
& 0.895 & \best{0.927} & \best{0.920} & 0.841 \\
PlotPilot
& GPT-5.4
& \best{0.899} & 0.915 & 0.897 & \best{0.886} \\
\midrule
DAAgent
& Qwen3.7-plus
& 0.813 & 0.902 & 0.828 & 0.716 \\
PlotPilot
& Qwen3.7-plus
& \best{0.856} & \best{0.915} & \best{0.874} & \best{0.784} \\
\midrule
DAAgent
& DeepSeek V3.2
& 0.883 & 0.890 & 0.920 & \best{0.841} \\
PlotPilot
& DeepSeek V3.2
& \best{0.903} & \best{0.939} & \best{0.931} & \best{0.841} \\
\bottomrule
\end{tabular}
\normalsize
\caption*{Note. Only PlotPilot uses a VLM, reusing its LLM when vision-capable and otherwise defaulting to GPT-4o-mini.}
\caption{Standard-benchmark results on InfiAgent-DABench.}
\label{tab:infiagent_results}
\end{table}

\begin{table}[!b]
\centering
\small
\setlength{\tabcolsep}{2.0pt}
\begin{tabular}{ll ccc ccc}
\toprule
\multirow{2}{*}{Agent}
& \multirow{2}{*}{Backbone}
& \multicolumn{3}{c}{Insight}
& \multicolumn{3}{c}{Summary} \\
\cmidrule(lr){3-5}
\cmidrule(lr){6-8}
& & R-1 & EVS & AES
& R-1 & EVS & AES \\
\midrule
AgentPoirot
& GPT-5.4
& 0.21 & \best{6.60} & \best{0.63}
& \best{0.25} & 5.82 & 0.45 \\
PlotPilot
& GPT-5.4
& \best{0.29} & 5.92 & 0.54
& \best{0.25} & \best{7.32} & \best{0.63} \\
\midrule
AgentPoirot
& Qwen3.7-plus
& 0.23 & \best{6.04} & \best{0.56}
& 0.30 & 5.35 & 0.42 \\
PlotPilot
& Qwen3.7-plus
& \best{0.32} & 5.00 & 0.49
& \best{0.32} & \best{6.15} & \best{0.57} \\
\midrule
AgentPoirot
& DeepSeek V3.2
& 0.23 & \best{5.98} & \best{0.56}
& 0.32 & 5.09 & 0.39 \\
PlotPilot
& DeepSeek V3.2
& \best{0.33} & 5.35 & 0.47
& \best{0.35} & \best{5.97} & \best{0.55} \\
\bottomrule
\end{tabular}
\normalsize
\caption*{Note. Only PlotPilot uses a VLM.
PlotPilot uses vision-capable LLMs as its VLM and GPT-4o-mini otherwise.
R-1 and AES denote ROUGE-1 and AES-Prec.
Insight metrics evaluate atomic insights, whereas Summary metrics evaluate the final consolidated response for each task.}
\caption{Standard-benchmark results on InsightBench.}
\label{tab:insightbench_results}
\end{table}

\begin{table*}[t]
\centering
\small
\setlength{\tabcolsep}{3.0pt}
\begin{tabular}{ll cccc ccc}
\toprule
\multirow{2}{*}{Agent} 
& \multirow{2}{*}{LLM}
& \multicolumn{4}{c}{Accuracy} 
& \multicolumn{3}{c}{Explanation} \\
\cmidrule(lr){3-6} 
\cmidrule(lr){7-9}
& 
& All & Easy & Medium & Hard
& ROUGE-1 & EVS & AES \\
\midrule

TaskWeaver & GPT-5.4
& \meanstd{0.622}{0.017} & \meanstd{0.787}{0.049} & \second{\meanstd{0.706}{0.023}} & \meanstd{0.473}{0.016}
& \meanstd{0.321}{0.009} & \meanstd{5.893}{0.199} & \meanstd{0.712}{0.025} \\

SheetAgent & GPT-5.4
& \meanstd{0.640}{0.009} & \second{\meanstd{0.847}{0.041}} & \meanstd{0.682}{0.016} & \meanstd{0.506}{0.020}
& \second{\meanstd{0.328}{0.011}} & \meanstd{5.956}{0.229} & \second{\meanstd{0.816}{0.029}} \\

PandasAI & GPT-5.4
& \second{\meanstd{0.644}{0.016}} & \meanstd{0.749}{0.038} & \meanstd{0.691}{0.018} & \second{\meanstd{0.556}{0.004}}
& \meanstd{0.327}{0.015} & \second{\meanstd{6.154}{0.079}} & \meanstd{0.801}{0.010} \\

PlotPilot & GPT-5.4
& \best{\meanstd{0.711}{0.012}} & \best{\meanstd{0.874}{0.025}} & \best{\meanstd{0.748}{0.023}} & \best{\meanstd{0.602}{0.016}}
& \best{\meanstd{0.359}{0.009}} & \best{\meanstd{6.410}{0.104}} & \best{\meanstd{0.840}{0.026}} \\

\midrule

TaskWeaver & Qwen3.7-plus
& \second{\meanstd{0.669}{0.023}} & \second{\meanstd{0.831}{0.025}} & \second{\meanstd{0.703}{0.023}} & \second{\meanstd{0.563}{0.024}}
& \best{\meanstd{0.378}{0.013}} & \meanstd{6.426}{0.229} & \meanstd{0.794}{0.028} \\

SheetAgent & Qwen3.7-plus
& \meanstd{0.629}{0.032} & \meanstd{0.776}{0.050} & \meanstd{0.627}{0.051} & \meanstd{0.561}{0.009}
& \meanstd{0.327}{0.022} & \second{\meanstd{6.571}{0.181}} & \second{\meanstd{0.802}{0.042}} \\

PandasAI & Qwen3.7-plus
& \meanstd{0.632}{0.017} & \meanstd{0.792}{0.019} & \meanstd{0.630}{0.019} & \meanstd{0.558}{0.016}
& \meanstd{0.302}{0.012} & \meanstd{4.780}{0.193} & \meanstd{0.678}{0.028} \\

PlotPilot & Qwen3.7-plus
& \best{\meanstd{0.689}{0.015}} & \best{\meanstd{0.836}{0.033}} & \best{\meanstd{0.739}{0.010}} & \best{\meanstd{0.576}{0.012}}
& \second{\meanstd{0.344}{0.016}} & \best{\meanstd{6.910}{0.347}} & \best{\meanstd{0.838}{0.040}} \\

\midrule

TaskWeaver & DeepSeek V3.2
& \second{\meanstd{0.460}{0.022}} & \meanstd{0.689}{0.028} & \meanstd{0.445}{0.033} & \second{\meanstd{0.364}{0.013}}
& \best{\meanstd{0.299}{0.013}} & \meanstd{4.702}{0.268} & \best{\meanstd{0.653}{0.044}} \\

SheetAgent & DeepSeek V3.2
& \meanstd{0.436}{0.011} & \second{\meanstd{0.694}{0.025}} & \second{\meanstd{0.470}{0.019}} & \meanstd{0.284}{0.012}
& \second{\meanstd{0.252}{0.003}} & \second{\meanstd{4.730}{0.326}} & \meanstd{0.597}{0.022} \\

PandasAI & DeepSeek V3.2
& \meanstd{0.414}{0.019} & \meanstd{0.617}{0.034} & \meanstd{0.448}{0.021} & \meanstd{0.289}{0.012}
& \meanstd{0.217}{0.026} & \meanstd{3.981}{0.247} & \meanstd{0.610}{0.034} \\

PlotPilot & DeepSeek V3.2
& \best{\meanstd{0.654}{0.017}} & \best{\meanstd{0.765}{0.025}} & \best{\meanstd{0.673}{0.027}} & \best{\meanstd{0.587}{0.009}}
& \meanstd{0.241}{0.015} & \best{\meanstd{5.654}{0.233}} & \second{\meanstd{0.652}{0.031}} \\

\bottomrule
\end{tabular}
\normalsize

\caption*{Note. Only PlotPilot uses a VLM: its LLM when vision-capable, or GPT-4o-mini otherwise.
AES denotes AES-Prec. Values are mean ± sample standard deviation over three runs;
best and second-best results per LLM group are bold and underlined.
}
\caption{Accuracy and explanation results on StructReveal-Bench.}
\label{tab:structreveal_results}
\end{table*}

\begin{table*}[t]
\centering
\small
\setlength{\tabcolsep}{3.4pt}
\begin{tabular}{lll cccc cc}
\toprule
\multirow{2}{*}{Agent}
& \multirow{2}{*}{Variant}
& \multirow{2}{*}{VLM}
& \multicolumn{4}{c}{Accuracy}
& \multicolumn{2}{c}{Explanation} \\
\cmidrule(lr){4-7}
\cmidrule(lr){8-9}
& & 
& All & Easy & Medium & Hard
& EVS & AES \\
\midrule

TaskWeaver 
& Original 
& --
& \meanstd{0.460}{0.022} & \meanstd{0.689}{0.028} & \meanstd{0.445}{0.033} & \meanstd{0.364}{0.013}
& \meanstd{4.702}{0.268} & \best{\meanstd{0.653}{0.044}} \\

TaskWeaver 
& Visual Access 
& GPT-4o-mini
& \best{\meanstd{0.590}{0.023}} & \best{\meanstd{0.803}{0.043}} & \best{\meanstd{0.576}{0.019}} & \best{\meanstd{0.501}{0.020}}
& \best{\meanstd{5.250}{0.266}} & \best{\meanstd{0.653}{0.028}} \\

\midrule

SheetAgent 
& Original 
& --
& \meanstd{0.436}{0.011} & \best{\meanstd{0.694}{0.025}} & \meanstd{0.470}{0.019} & \meanstd{0.284}{0.012}
& \meanstd{4.730}{0.326} & \meanstd{0.597}{0.022} \\

SheetAgent 
& Visual Access 
& GPT-4o-mini
& \best{\meanstd{0.482}{0.023}} & \meanstd{0.689}{0.043} & \best{\meanstd{0.545}{0.018}} & \best{\meanstd{0.331}{0.018}}
& \best{\meanstd{5.576}{0.232}} & \best{\meanstd{0.709}{0.024}} \\

\midrule

PandasAI 
& Original 
& --
& \meanstd{0.414}{0.019} & \best{\meanstd{0.617}{0.034}} & \meanstd{0.448}{0.021} & \meanstd{0.289}{0.012}
& \meanstd{3.981}{0.247} & \best{\meanstd{0.610}{0.034}} \\

PandasAI 
& Visual Access
& GPT-4o-mini
& \best{\meanstd{0.474}{0.021}} & \meanstd{0.557}{0.043} & \best{\meanstd{0.500}{0.016}} & \best{\meanstd{0.413}{0.027}}
& \best{\meanstd{4.224}{0.232}} & \meanstd{0.557}{0.020} \\

\midrule

PlotPilot
& Original
& GPT-4o-mini
& \best{\meanstd{0.654}{0.017}} & \best{\meanstd{0.765}{0.025}} & \best{\meanstd{0.673}{0.027}} & \best{\meanstd{0.587}{0.009}}
& \best{\meanstd{5.654}{0.233}} & \best{\meanstd{0.652}{0.031}} \\

\bottomrule
\end{tabular}
\normalsize
\caption*{Note.
All methods use DeepSeek V3.2 as the LLM. Visual Access grants each baseline PlotPilot's plotting tools and GPT-4o-mini VLM backend; PlotPilot also uses GPT-4o-mini as its VLM. AES denotes AES-Prec. Values are reported as mean ± sample standard deviation over three runs. Bold indicates the better result within each baseline pair.}
\caption{Matched visual-access controls on StructReveal-Bench.}
\label{tab:matched_visual_controls}
\end{table*}

\section{Main Results}

\subsection{Standard-Benchmark Results}

Tables~\ref{tab:infiagent_results} and~\ref{tab:insightbench_results} show that PlotPilot remains competitive on standard benchmarks across evaluated backbones and metrics. On InfiAgent-DABench, it matches or exceeds DAAgent's overall accuracy and leads on hard tasks under GPT-5.4. On InsightBench, it improves insight-level ROUGE-1 and matches or exceeds AgentPoirot on all summary metrics but trails on insight-level EVS and AES-Prec. This pattern may partly reflect a granularity mismatch: InsightBench evaluates atomic reference insights, whereas PlotPilot produces broader evidence-oriented observations consolidated during final synthesis. These benchmarks therefore assess standard-task compatibility rather than directly evaluate evidence-aware claim adjudication. We interpret the results as preserved standard-task capability, not uniform dominance across intermediate metrics or output granularities.

\subsection{StructReveal-Bench Results}

\begin{table*}[t]
\centering
\small
\setlength{\tabcolsep}{1.8pt}
\begin{tabular}{lccc ccc ccc}
\toprule
\multirow{2}{*}{Variant}
& \multicolumn{3}{c}{Components}
& \multicolumn{3}{c}{GPT-5.4}
& \multicolumn{3}{c}{DeepSeek V3.2} \\
\cmidrule(lr){2-4} \cmidrule(lr){5-7} \cmidrule(lr){8-10}
& Vis. & Adaptive & Repair
& Acc. & EVS & AES
& Acc. & EVS & AES \\
\midrule

No Visualization
& \blackxmark & \blackxmark & \blackxmark
& \meanstd{0.563}{0.007} & \meanstd{5.926}{0.067} & \meanstd{0.742}{0.011}
& \meanstd{0.539}{0.008} & \second{\meanstd{5.446}{0.092}} & \best{\meanstd{0.655}{0.008}} \\

Repair Only
& \blackxmark & \blackxmark & \cmark
& \meanstd{0.619}{0.005} & \meanstd{6.117}{0.075} & \meanstd{0.787}{0.010}
& \meanstd{0.566}{0.005} & \meanstd{5.179}{0.036} & \meanstd{0.644}{0.017} \\

Forced Visualization
& \cmark & \blackxmark & \blackxmark
& \meanstd{0.592}{0.008} & \meanstd{6.002}{0.079} & \meanstd{0.773}{0.015}
& \meanstd{0.550}{0.006} & \meanstd{5.194}{0.042} & \meanstd{0.639}{0.003} \\

Forced Visualization + Repair
& \cmark & \blackxmark & \cmark
& \second{\meanstd{0.643}{0.012}} & \second{\meanstd{6.141}{0.152}} & \second{\meanstd{0.793}{0.008}}
& \second{\meanstd{0.584}{0.002}} & \meanstd{5.340}{0.058} & \meanstd{0.634}{0.024} \\

Adaptive w/o Repair
& \cmark & \cmark & \blackxmark
& \meanstd{0.544}{0.008} & \meanstd{5.819}{0.057} & \meanstd{0.714}{0.009}
& \meanstd{0.512}{0.008} & \meanstd{5.176}{0.059} & \meanstd{0.636}{0.007} \\

PlotPilot
& \cmark & \cmark & \cmark
& \best{\meanstd{0.711}{0.012}} & \best{\meanstd{6.410}{0.104}} & \best{\meanstd{0.840}{0.026}}
& \best{\meanstd{0.654}{0.017}} & \best{\meanstd{5.654}{0.233}} & \second{\meanstd{0.652}{0.031}} \\

\bottomrule
\end{tabular}
\normalsize
\caption*{Note. Vis.: visualization access; Adaptive: selective triggering; Repair: verification-driven local repair.
AES denotes AES-Prec. Mean ± sample standard deviation over three runs.
Best and second-best results per backbone are bold and underlined.}
\caption{Mechanism ablation on StructReveal-Bench.}
\label{tab:ablation_llm_vlm}
\end{table*}

\begin{figure*}[t]
    \centering
    \includegraphics[width=0.76\textwidth]{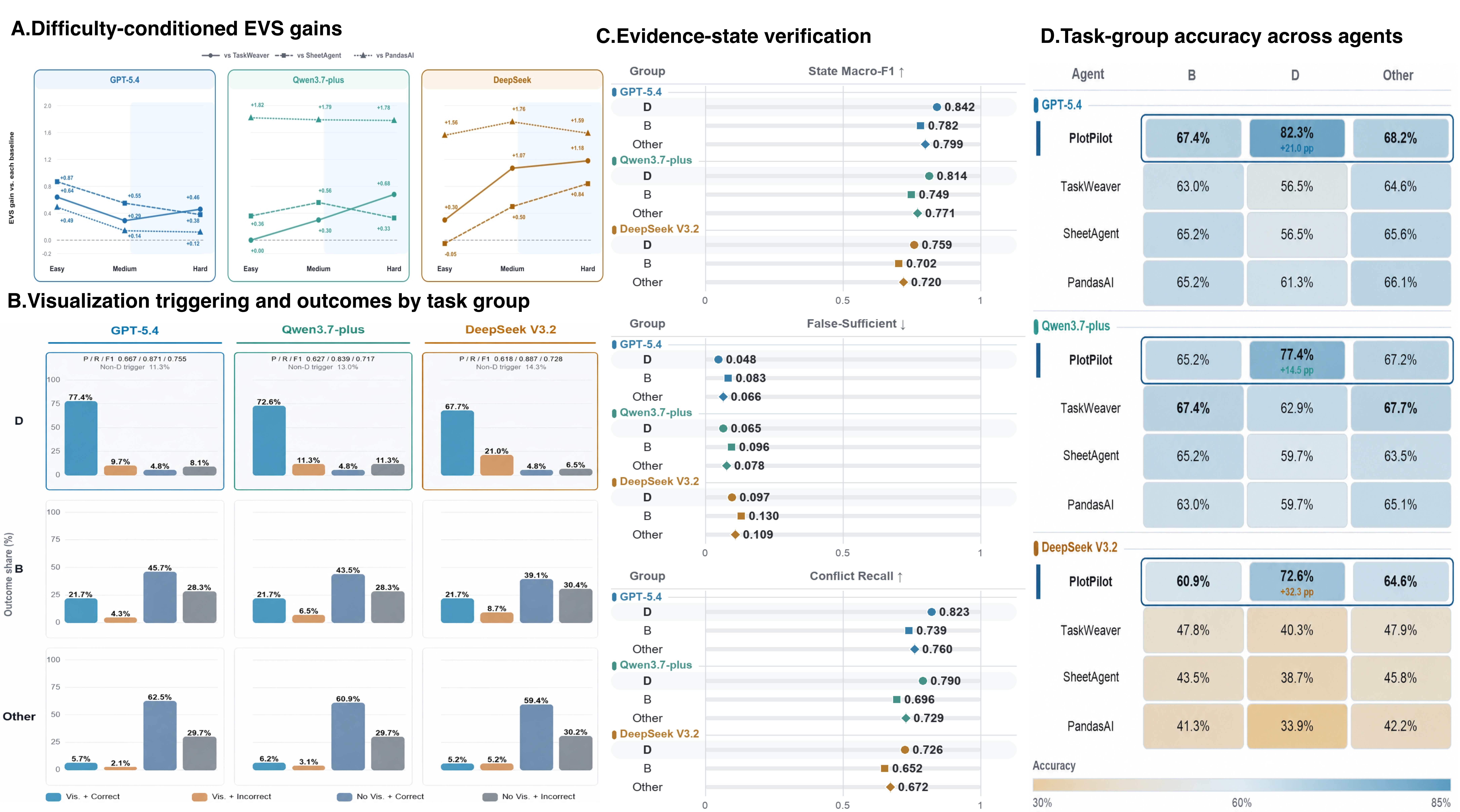}
    \caption{Outcome- and process-level analysis on StructReveal-Bench. Panel A reports difficulty-conditioned EVS gains; Panels B--D show visualization outcomes, evidence-state verification, and task-group accuracy.}
    \label{fig:behavioral_breakdown}
\end{figure*}

PlotPilot has the highest overall accuracy under all three backbones (Table~\ref{tab:structreveal_results}), exceeding the strongest external baseline by 6.67, 2.00, and 19.44 percentage points under GPT-5.4, Qwen3.7-plus, and DeepSeek V3.2, respectively. Gains are broad for GPT-5.4, concentrated on medium instances for Qwen3.7-plus, and largest on medium and hard instances for DeepSeek V3.2. PlotPilot also leads on EVS under all three backbones and AES-Prec under GPT-5.4 and Qwen3.7-plus, while ROUGE-1 is less consistent. Accuracy and EVS thus provide the clearest evidence of improvement.

\subsection{Matched Visual-Access Controls}

Table~\ref{tab:matched_visual_controls} reports matched visual-access controls testing whether PlotPilot's gains arise from plotting access and a vision backend alone. Under DeepSeek V3.2, gains over the strongest Visual Access baseline are 6.44 points overall, 9.70 on medium instances, and 8.53 on hard instances; PlotPilot trails TaskWeaver with Visual Access by 3.83 points on easy instances. Visual Access improves every baseline's EVS but affects AES-Prec inconsistently; PlotPilot leads on EVS, whereas SheetAgent with Visual Access leads on AES-Prec. The difficulty pattern suggests that unrestricted visual access can help when hidden structure matters but may add unnecessary analysis on easier tasks without claim-conditioned evidence selection. Matched visual resources do not reproduce the full workflow's StructReveal-Bench accuracy, with gaps persisting on structurally demanding medium and hard instances. These matched controls support gains from claim-conditioned selection and downstream repair on harder tasks, suggesting workflow coordination, not visual capability alone, as the more plausible source.

\section{Ablation and Process Analysis}

\subsection{Mechanism Ablation}

Table~\ref{tab:ablation_llm_vlm} shows a component-interaction pattern under GPT-5.4 and DeepSeek V3.2. Visualization alone yields modest gains, whereas Repair Only provides larger yet incomplete improvements. Combining forced visualization and repair outperforms either alone, suggesting that gains depend on integrating newly acquired structural evidence into subsequent reasoning. Adaptive Visualization without Repair falls below No Visualization, whereas PlotPilot exceeds Forced Visualization + Repair by 6.78 and 7.00 percentage points. This reversal is consistent with component interaction rather than additivity: adaptive evidence acquisition may expose additional contradictions, making effective repair important. PlotPilot leads on EVS under both backbones, while DeepSeek V3.2 AES-Prec remains mixed across variants.

\subsection{Process-Level Analysis}

Figure~\ref{fig:behavioral_breakdown} combines outcome- and process-level evidence. Panel A shows difficulty-conditioned EVS gains, strongest for PlotPilot on medium and hard instances. Panel D shows accuracy gains concentrate on the visualization-driven subset: PlotPilot exceeds the strongest baseline by 21.0, 14.5, and 32.3 percentage points under GPT-5.4, Qwen3.7-plus, and DeepSeek V3.2, respectively. Outside Type D, gains remain backbone-dependent, not uniformly positive. Panel B shows selective rather than indiscriminate plotting across backbones. Visualization is triggered on 83.9--88.7\% of D tasks but only 11.3--14.3\% of non-D tasks, with D-aligned F1 between 0.717 and 0.755; within D, visualization-triggered traces are consistently associated with higher accuracy. Because triggering depends on evidence gaps, this association does not establish a causal advantage of visual encoding.

Panel C evaluates the verifier. State Macro-F1 ranges from 0.759 to 0.842 on D, false-sufficient rates remain between 4.8\% and 9.7\%, and conflict recall ranges from 0.726 to 0.823. On D, local repair corrects 66.7--77.8\% of initially incorrect claims, while harmful revisions remain at 8.3--15.4\%. False-sufficient decisions may cause premature acceptance, missed conflicts may delay repair, and revisions may introduce errors. Aggregate Macro-F1 can mask these asymmetric errors, so error-specific rates and repair outcomes should be interpreted jointly when assessing the reliability of the control loop. These results support verification as a fallible control mechanism rather than a correctness guarantee.

\section{Conclusion and Limitations}

StructReveal-Bench evaluates evidential failure across raw-table workflow demands, including a visualization-driven subset. PlotPilot couples selective visualization with verification-driven local repair in a claim-centered loop, achieving the highest StructReveal-Bench accuracy across three backbones while remaining competitive on standard benchmarks. The evaluated configurations suggest benefits from selective evidence acquisition and local repair, while verifier errors and harmful revisions remain.

Our evaluation focuses on statistically deceptive raw-table tasks and does not establish generalization to independently constructed evidence-sufficiency tasks or held-out deception mechanisms. Standard benchmarks assess general analytical competence, while gains outside Type D remain backbone-dependent. Automatic explanation scoring, verifier errors, and budget-limited outputs introduce uncertainty. The controls do not isolate visual encoding under information-equivalent non-visual conditions. Future work should evaluate unseen mechanisms and real-world workflows.

\FloatBarrier

\end{document}